\documentclass[11pt]{article}
\usepackage[T1]{fontenc}
\usepackage{lmodern}
\usepackage{microtype}
\usepackage[margin=1in]{geometry}
\usepackage{amsmath,amsthm,amssymb}
\usepackage{booktabs}
\usepackage{enumitem}
\usepackage{placeins}
\usepackage{tabularx}
\usepackage{multirow}
\usepackage[numbers,sort&compress]{natbib}
\usepackage{xcolor}
\usepackage{graphicx}
\usepackage{caption}
\usepackage[colorlinks=true,linkcolor=blue!50!black,citecolor=blue!50!black,urlcolor=blue!50!black]{hyperref}
\hypersetup{pdftitle={ExactLLM: Exhaustively Evaluated Language-Model Games for Benchmarking Shapley Value and Interaction Estimators},pdfauthor={Oguzhan Katar}}

\mathchardef\UrlBigBreakPenalty=100
\mathchardef\UrlBreakPenalty=2000



\makeatletter
\renewcommand\subsection{\@startsection{subsection}{2}{\z@}{-2.5ex \@plus -.8ex \@minus -.2ex}{1ex \@plus .2ex}{\normalfont\large\bfseries}}
\makeatother

\theoremstyle{plain}

\theoremstyle{definition}

\theoremstyle{remark}

\newcommand{\R}{\mathbb{R}}
\newcommand{\relerr}{\mathrm{RSE}}
\newcommand{\Bench}{ExactLLM}
\newcommand{\RepoURL}{\url{https://github.com/oguzhankatar/ExactLLM}}
\newcommand{\NGamesLLM}{1{,}960}
\newcommand{\NModels}{nine}
\newcommand{\NPassesM}{17.9}
\newcommand{\NEstConfigs}{34}
\newcommand{\NEstDistinct}{31}
\newcommand{\NEstMethods}{19}
\newcommand{\NBudgets}{six (seven for $N=16$)}
\newcommand{\NRuns}{1{,}416{,}780}
\newcommand{\NRunsLLM}{1{,}215{,}840}
\newcommand{\NRunsRef}{200{,}940}
\newcommand{\NRunsError}{56{,}430}
\newcommand{\NRunsConstant}{19{,}337}
\newcommand{\NoiseShareMed}{$4.9\times10^{-5}$}
\newcommand{\NoiseShareMax}{$1.8\times10^{-3}$}
\newcommand{\GPUHours}{about $14$}
\newcommand{\ValidityHours}{$1.8$}
\newcommand{\CPUHours}{$322$}
\newcommand{\RefDevMed}{$0.0065$}
\newcommand{\RefDevMedBF}{$0.027$}
\newcommand{\RefSignFlip}{$0.07\%$}
\newcommand{\RefSignFlipBF}{$0.34\%$}
\newcommand{\MassMed}{$0.998$}
\newcommand{\MassLow}{$4.6\%$}
\newcommand{\MassLowWhere}{TREC questions on Granite-3.3-2B ($59\%$ of their coalitions) and SST-2 sentences on Mistral-7B ($31\%$) and SmolLM3-3B ($29\%$)}

\title{\Bench: Exhaustively Evaluated Language-Model Games\\ for Benchmarking Shapley Value and Interaction Estimators}
\author{Oguzhan Katar\\[2pt]
\small Department of Software Engineering, Faculty of Technology,\\
\small Firat University, Elazig, T\"urkiye\\
\small \href{mailto:okatar@firat.edu.tr}{okatar@firat.edu.tr}}
\date{December 2026}

\begin{document}
\microtypesetup{protrusion=false,expansion=false}
\maketitle

\begin{abstract}
Shapley values and Shapley interactions of large language model (LLM) inputs are computed by estimators that query the model on a few hundred coalitions, yet they are evaluated on games whose exact values are cheap: synthetic sums of unanimity games (SOUM) and a small DistilBERT classifier. We release \Bench{}, the complete value tables of \NGamesLLM{} games from nine open instruction-tuned LLMs with $1$ to $8$ billion parameters on four classification tasks, with $12$- or $16$-word players, and their exact Shapley values, Shapley interaction indices (SII) and Faithful Shapley interaction indices (FSII). With $12$ players, LLM games are far less additive than DistilBERT games with a log-odds or $2p-1$ value: $11$ to $23\%$ of their variance lies in interactions of order four and above, against $3$ to $4\%$, and they need $5$ to $15$ times as many Fourier coefficients to carry $90\%$ of the variance; the jump-valued game of shapiq~1.4 lies in their range. Scoring \NEstConfigs{} configurations of \NEstMethods{} estimators from shapiq~1.9 in \NRuns{} runs, we find that regression-adjusted Monte Carlo (RegressionMSR) is the most accurate Shapley value estimator at every budget for every model. For interactions, the tree-proxy estimator ProxySHAP leads up to $1{,}024$ queries with $12$ players, and SVARM-IQ or paired regression beyond. On log-odds DistilBERT, the Shapley value regression estimators and ProxySHAP appear four to six times more accurate than on LLM games, and two to three times on the same sentences. Rankings transfer better than error levels: on the same task the DistilBERT games order the estimators nearly as well as another LLM, but at small budgets log-odds DistilBERT does not favor RegressionMSR over estimators with up to twice its error on LLMs, and where the best interaction estimator changes, a choice made on it or on another LLM can have four times the lowest error. The value tables load as shapiq games and need no graphics card.
\end{abstract}

\section{Introduction}\label{sec:intro}

Shapley values (SV)~\citep{shapley1953} and the interaction indices built on them~\citep{grabisch1999,sundararajan2020,tsai2023} are among the most widely used tools for explaining the predictions of machine learning models~\citep{lundberg2017,lundberg2020,rozemberczki2022,chen2023}. For a prediction on an input with $N$ features, here the words of a prompt, they are computed from a value function $v(S)$ defined on all $2^N$ coalitions $S$ of features, typically the output of the model when only the features in $S$ are kept~\citep{covert2021}. Exact computation needs all $2^N$ values. For a large language model (LLM), every value is a forward pass, so practical explanations rely on estimators that query $v$ on a few hundred or a few thousand coalitions: permutation, stratified and multilinear-extension sampling~\citep{castro2009,maleki2013,okhrati2021,mitchell2022}, regression estimators in the family of Kernel SHapley Additive exPlanations (KernelSHAP)~\citep{lundberg2017,covertlee2021,musco2025,olsen2025,fumagalli2026poly,fumagalli2026odd}, stratified estimators without marginal contributions and estimators of interactions of any order~\citep{kolpaczki2024svarm,kolpaczki2024,fumagalli2023,fumagalli2024}, estimators that fit a surrogate model to the queried values~\citep{witter2025msr,thies2026,butler2025}, and sparse transforms that recover the interactions of a model from few queries~\citep{kang2025}. Estimators of this kind have been applied to transformer classifiers and small language models~\citep{kokalj2021,singhvi2025}, surveyed for natural language processing~\citep{mosca2022}, and are now applied to LLM inputs~\citep{enouen2024,horovicz2024,kang2025,butler2025,sengupta2025}.

How accurate are these estimators on the games that LLMs actually induce? Answering this question requires games whose exact SV are known. Current evaluations obtain them from three sources: synthetic games with known structure, such as sums of unanimity games (SOUM); tree models, for which TreeSHAP gives exact values; and small neural models with few enough players for full enumeration, most often the DistilBERT sentiment game of shapiq with $14$ token players~\citep{muschalik2024,fumagalli2026odd,fumagalli2026poly} or a DistilBERT classifier fine-tuned on the binary Stanford Sentiment Treebank (SST-2), applied to IMDb sentences of $14$ word players with absent words masked~\citep{uribarri2026}. None of these is an LLM. The interaction structure of a value function decides which estimator works: regression estimators are exact for games of low degree~\citep{fumagalli2024,fumagalli2026poly}, sparse transforms for games with few interactions~\citep{kang2025}, and the error of sampling estimators grows with the variance of marginal contributions~\citep{maleki2013}. If LLM games differ from the proxies in these respects, estimator rankings obtained on the proxies need not carry over.

\begin{figure}[tp]
\centering
\includegraphics[width=\linewidth]{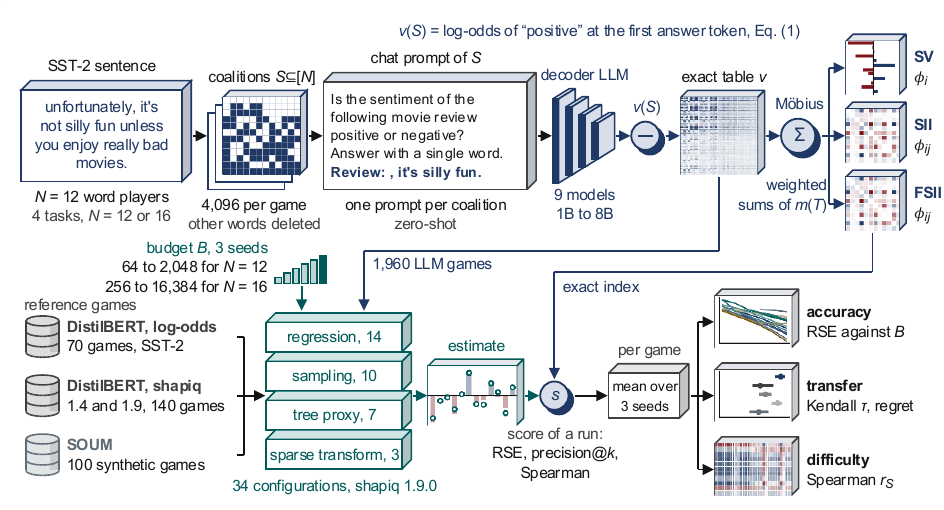}
\caption{Overview of \Bench{}. Top: an exact LLM game. The $N=12$ words of a sentence from SST-2, in which the clitic ``'s'' is a word of its own, are the players; a coalition $S$ keeps its words and deletes the others, so that in the prompt for the coalition shown the review begins with the comma left by the deleted first word (``Review: , it's silly fun.''). The value $v(S)$ is the log-odds of ``positive'' at the first answer token, Eq.~\eqref{eq:value}, here of Qwen3-8B, and all $2^{12}$ coalitions are evaluated. The M\"obius transform of the value table gives the dividends $m(T)$, and weighted sums of them give the exact SV ($\phi_i$; navy positive, bordeaux negative) and the SII and FSII of all pairs ($\phi^{\mathrm{SII}}_{ij}$, $\phi^{\mathrm{FSII}}_{ij}$). Bottom: every configuration of an estimator is run on every game at each budget $B$ of queries with three seeds; the estimate shown is one run of regression-adjusted Monte Carlo (RegressionMSR) at $128$ queries against the exact SV. Each run is scored against the exact index by the relative squared error (RSE), the precision among the $k$ largest players or pairs and the Spearman correlation, the scores are averaged over seeds, and the per-game scores feed the accuracy, transfer and difficulty analyses. The reference games are the DistilBERT and SOUM games on which estimators are usually evaluated.}
\label{fig:overview}
\end{figure}

This paper provides exact ground truth at LLM scale and uses it to measure how current estimators perform. Exhaustive enumeration of small LLM games has been reported before: to measure game structure~\citep{qin2026prompt,katar2026}, to score SV estimators on nine games of two Qwen models, six on photographs and three on texts~\citep{uribarri2026}, to explain predictions directly~\citep{sengupta2025}, and as a reference within single applications~\citep{naudot2025llmshap,horovicz2024,muszynski2026mllmshap,mohammadi2026tokennoise}, and the exact tables of six decoder LLMs on $24$ sentiment sentences were released with an earlier study~\citep{katar2026}. To our knowledge, \Bench{} is the first released collection of exhaustively evaluated decoder-LLM games that spans several tasks and model families, and the first benchmark that scores SV and Shapley interaction estimators against exact LLM values on more than a few dozen games. The contributions are as follows.
\begin{enumerate}[leftmargin=*,itemsep=2pt]
\item A dataset of exact LLM games. \Bench{} contains the complete value tables of \NGamesLLM{} games from \NModels{} open instruction-tuned LLMs of six families with $1$ to $8$ billion parameters, on four classification tasks (sentiment, grammatical acceptability, question type and natural language inference). There are $50$ inputs per task with $N=12$ word players for every model and $20$ per task with $N=16$ for two models; the value tables took \NPassesM{} million forward passes. Every table comes with an estimate of its floating-point noise and with its exact SV, Shapley interaction indices (SII) and Faithful Shapley interaction indices (FSII) of order two. The release adds a loader that returns the games as shapiq~\citep{muschalik2024} objects, a scoring script that fixes budgets, seeds and metrics for new estimators, and a datasheet~\citep{gebru2021}.
\item The structure of LLM games. We measure how the variance of LLM games is distributed over interaction orders, how sparse their spectra are and how large their tensor-train ranks are, and compare them with the DistilBERT and synthetic games on which estimators are usually tested, including the sentiment game of the shapiq benchmark itself.
\item An estimator benchmark. We evaluate \NEstConfigs{} configurations of \NEstMethods{} estimators from shapiq~1.9.0, including the estimators published in 2025 and 2026, for SV, SII and FSII at \NBudgets{} query budgets, three seeds each, \NRuns{} runs in total, and report accuracy, top-$k$ recovery and rank agreement.
\item Transfer and difficulty. We test whether estimator rankings on the proxy games predict rankings on LLM games, separating the effect of the task from that of the model, and identify which measurable properties of a game are associated with the error of each estimator family.
\end{enumerate}
Figure~\ref{fig:overview} gives an overview of the benchmark. All value tables, scripts and results are released under open licenses (\RepoURL).

\section{Related work}\label{sec:related}

\subsection{Shapley values and interaction indices}\label{sec:rel-indices}
The SV~\citep{shapley1953} is the unique efficient, symmetric, additive attribution that gives nothing to null players. Interaction indices extend it to coalitions of players: the SII~\citep{grabisch1999}, its aggregated variant $k$-SII~\citep{bordt2023}, estimated by SHAP-IQ~\citep{fumagalli2023}, the Shapley--Taylor index~\citep{sundararajan2020} and the FSII~\citep{tsai2023}, the best approximation of the game by a function of degree $k$ in a Shapley-weighted least-squares sense. All of them are linear in the Harsanyi dividends of the game~\citep{harsanyi1963,grabisch2000,sundararajan2020,tsai2023}. In explanations, $v(S)$ is the model output when the features outside $S$ are removed, replaced or marginalized~\citep{covert2021}; for text, the absent words are commonly deleted~\citep{horovicz2024} or replaced by a mask or padding token~\citep{kokalj2021,enouen2024}.

\subsection{Estimators}\label{sec:rel-estimators}
Sampling estimators average marginal contributions over sampled permutations~\citep{castro2009,mitchell2022}, strata of coalition sizes~\citep{maleki2013} or the multilinear extension~\citep{okhrati2021}. KernelSHAP~\citep{lundberg2017} solves a weighted least-squares problem whose solution is the SV, and has been improved by paired sampling~\citep{covertlee2021}, leverage-score sampling~\citep{musco2025}, reweighting~\citep{olsen2025} and polynomial or odd-part regression~\citep{fumagalli2026poly,fumagalli2026odd}; $k$-additive regression (kADD-SHAP)~\citep{pelegrina2023} fits a game of bounded degree. SVARM and SVARM-IQ~\citep{kolpaczki2024svarm,kolpaczki2024} stratify by coalition size without marginal contributions, SHAP-IQ~\citep{fumagalli2023} and KernelSHAP-IQ~\citep{fumagalli2024} estimate interactions of any order, and the Spectral Explainer (SPEX) and ProxySPEX~\citep{kang2025,butler2025} recover sparse Fourier spectra and the M\"obius interactions that follow from them, ProxySPEX through a gradient-boosted tree proxy, in shapiq a LightGBM model~\citep{ke2017}. RegressionMSR~\citep{witter2025msr} fits a tree proxy to the queried values, reads its exact SV and corrects them by a Monte Carlo estimate on the residual; ProxySHAP~\citep{thies2026} reads interaction indices from such a proxy, with the residual correction as an option that shapiq~1.9.0 leaves off by default, and ShaplEIG~\citep{rundel2026shapleig} chooses the coalitions to query by Bayesian experimental design. Tensor-network surrogates compute SV and interactions from a low-rank representation of the game~\citep{heidari2026tnshap,heidari2026tnshapg}, SV are exactly tractable for models that are themselves tensor networks~\citep{marzouk2025}, and the size of such representations is governed by cross-cut interactions~\citep{katar2026}. The shapiq library~\citep{muschalik2024} implements most of these estimators behind a common interface, which we use throughout.

\subsection{Ground truth for estimator evaluation}\label{sec:rel-groundtruth}
Benchmarks of explanation methods have mostly evaluated faithfulness without ground truth~\citep{hooker2019,agarwal2022}, and in part against the known feature importances of synthetic data~\citep{agarwal2022}; XAI-Bench~\citep{liu2021xaibench} obtains ground-truth SV from synthetic tabular distributions. For estimators of a fixed index, the natural reference is the exact index, and current evaluations obtain it in three ways. Synthetic games with known dividends, such as SOUM, have closed-form indices~\citep{fumagalli2023,muschalik2024}. Tree ensembles admit exact computation by TreeSHAP~\citep{lundberg2020}. Small neural models are enumerated exhaustively: the shapiq benchmark contains a DistilBERT sentiment game on movie reviews with $14$ token players, together with image and tabular games~\citep{muschalik2024}, and recent estimator papers rely on the same games~\citep{fumagalli2026odd,fumagalli2026poly,thies2026}. Uribarri and Matakos~\citep{uribarri2026} prove lower bounds on the number of coalitions that exact SV require when interactions are of bounded order and compare their estimator ArraySHAP with $13$ estimators, $12$ of them from shapiq, on tabular, DistilBERT and vision-transformer games, where they also compare their pair index with the interaction estimators of shapiq, and on nine exact games of two Qwen models with $16$ features, six on photographs and three on texts. Verified SHAP~\citep{boetius2026} uses neural-network verification to bound, and for few features compute exactly, the SV of small tabular and image networks. A benchmark of neural Shapley estimators compares them with exact values on tabular data~\citep{napolitano2024bones}, and MotionBench-XAI evaluates attributions in spatiotemporal models against synthetic ground truth~\citep{papillon2026motionbench}; neither contains language models. To our knowledge, no public dataset provides exact games from several LLMs and tasks, exact LLM values have served to check interaction estimates on at most nine games, and there only for the strongest pair~\citep{uribarri2026}, and estimator rankings have not been compared between LLM games and the proxies.

\subsection{Shapley explanations of LLMs}\label{sec:rel-llm}
TokenSHAP~\citep{horovicz2024} estimates the SV of prompt tokens by Monte Carlo sampling and evaluates them by the importance they give to randomly inserted words and against exact values on short prompts, TextGenSHAP~\citep{enouen2024} scales Shapley explanations to long documents in question answering and retrieval, and SPEX and ProxySPEX~\citep{kang2025,butler2025} identify interactions in LLM prompts with hundreds and up to about a thousand players. These methods are evaluated by faithfulness or reconstruction error of the queried values, because exact indices are out of reach at their scale; ProxySPEX, for instance, takes KernelSHAP with $10{,}000$ queries as its Shapley reference~\citep{butler2025}. Exhaustive enumeration of LLM games has so far served single studies on small inputs. The mllm-shap platform~\citep{muszynski2026mllmshap} compares five SV estimators with exact values on $27$ short inputs of one text--audio model, with a similarity of the generated outputs as the value. Token Noise~\citep{mohammadi2026tokennoise} computes exact SV over $11$ or $12$ players, edits of the wording and format of a prompt and a price change, for four open-weight models in simulated choice experiments and samples permutations for word-level games. Both studies concern SV only, in one task setting each, and neither evaluates interaction indices. Harsanyi interactions computed from all $2^N$ masked inputs have been used to argue that trained networks encode few salient interactions~\citep{ren2023sparse} and to measure the prompt sensitivity of $50$ open LLMs~\citep{qin2026prompt}. Shapley--Taylor interactions of GPT-2 and BERT have been related to syntactic structure~\citep{singhvi2025}, and Shapley interactions of LLMs, computed over all coalitions of a few phrases, to metaphor in natural language inference~\citep{sengupta2025}. The tensor-train ranks of exact LLM games with $N=12$ were measured in~\citep{katar2026}, where six models showed moderate ranks and a substantial share of variance in interactions of order three and higher on sentiment sentences.

\section{The benchmark}\label{sec:bench}

\subsection{Games and value function}\label{sec:games}
A game is a pair of a model and an input. Its players are the words of the input, $[N]=\{1,\dots,N\}$ in reading order. Punctuation is not a player and is always kept. For a coalition $S\subseteq[N]$ the input is rebuilt from the words in $S$, with the words outside $S$ deleted. Spacing is restored from the source text, a punctuation mark after a deleted word attaches to the previous kept token, and in the pre-tokenized SST-2 sentences a clitic such as ``n't'' is a player that attaches only to its own host. Questions of the Text REtrieval Conference question classification data (TREC) keep the tokenization of their source; in eight TREC inputs, seven with $N=12$ and one with $N=16$, the clitic ``'s'' is split into a kept apostrophe and a player ``s'', and in one input of the Corpus of Linguistic Acceptability (CoLA) the accented letter of ``fianc\'ee'' splits the word in two. The $74$ games of these nine inputs are valid games of their inputs and are flagged in the released metadata; leaving them out does not change which configuration is most accurate at any budget. The model receives a zero-shot instruction for the task (Appendix~\ref{app:prompts}), formatted with its own chat template with thinking modes disabled, and the value of $S$ is a log-odds read at the first answer token,
\begin{equation}\label{eq:value}
v(S)=\ln\sum_{a\in\mathcal A_{t}}p(a\mid S)-\ln\sum_{c\ne t}\sum_{a\in\mathcal A_{c}}p(a\mid S),
\end{equation}
where $\mathcal A_c$ contains the first tokens of answer word $c$ in four spellings (lower case and capitalized, with and without a leading space) and $t$ is the target answer. For the binary tasks the target is fixed (``positive'' for sentiment, ``yes'' for acceptability), so $v$ is the usual log-odds of the two answers; for the multi-class tasks it is the gold label, so $v$ is the log-odds of the gold answer against all others. The answer-token sets of different answers are disjoint for every model, which the measurement script checks; for some tokenizers a set contains a generic first token, for example the article ``A'' for ``abbreviation'' in Granite-3.3-2B. Coalitions are indexed in binary with player $1$ as the most significant bit, so a game is a vector $V\in\R^{2^N}$, equivalently an order-$N$ tensor with $V_{x_1\dots x_N}=v(\{i:x_i=1\})$.

\subsection{Tasks and inputs}\label{sec:tasks}
Table~\ref{tab:tasks} lists the four tasks: SST-2~\citep{socher2013,wang2019glue} gives the sentiment of movie-review sentences; CoLA~\citep{warstadt2019} the grammatical acceptability of sentences; TREC~\citep{li2002}, in the copy SetFit/TREC-QC, the coarse answer type of a question; and the Stanford Natural Language Inference corpus (SNLI)~\citep{bowman2015} the relation of a premise and a hypothesis, whose words are all players, premise first. Inputs were chosen deterministically, as the first examples in dataset order with exactly $N$ words, subject to the balancing rules and filters in the table. With $N=12$ there are $50$ inputs per task, $200$ games per model; with $N=16$ there are $20$ per task.

\begin{table}[!htb]
\centering\small
\caption{Tasks. ``Target'' is the answer $t$ of Eq.~\eqref{eq:value}, and $n_{\mathrm{task}}$ the number of inputs per task ($50$ for $N=12$, $20$ for $N=16$). Inputs are the first examples in the listed splits with exactly $N$ words that pass the filters. No abbreviation question qualifies, so TREC has five target classes; ``abbreviation'' remains an answer.}
\label{tab:tasks}
\begin{tabularx}{\linewidth}{@{}l>{\raggedright\arraybackslash}p{2.3cm}>{\raggedright\arraybackslash}X>{\raggedright\arraybackslash}p{4.1cm}@{}}
\toprule
task & source (splits) & answers; target & balancing and filters\\
\midrule
sentiment & SST-2 (validation, test) & positive, negative; target positive & no tokens such as ``-lrb-'' or ``-{}-''\\
acceptability & CoLA (validation, train) & yes, no; target yes & half acceptable\\
question type & TREC (test, train) & abbreviation, entity, description, person, location, number; target gold & ${\le}\lceil n_{\mathrm{task}}/4\rceil$ per class; no repeated question\\
inference & SNLI (test, validation) & yes, maybe, no for entailment, neutral, contradiction; target gold & ${\le}\lceil n_{\mathrm{task}}/3\rceil$ per label; each premise once; ${\ge}4$ premise and ${\ge}3$ hypothesis words\\
\bottomrule
\end{tabularx}
\end{table}

\subsection{Models}\label{sec:models}
The nine models are Qwen3 with $1.7$, $4$ and $8$ billion parameters~\citep{qwen3}, OLMo-2-Instruct with $1$ (release 0425) and $7$ billion (release 1124)~\citep{olmo2}, Mistral-7B-Instruct-v0.3, a later release of Mistral~7B~\citep{mistral7b}, Granite-3.3-2B-Instruct~\citep{granite33}, SmolLM3-3B~\citep{smollm3} and Phi-4-mini-instruct with $3.8$ billion~\citep{phi4mini}. All have open weights under the Apache~2.0 or MIT license and were run with the Transformers library~\citep{wolf2020} (version 5.20.1, with PyTorch 2.11.0) in half precision (float16) on one NVIDIA GeForce RTX~4090; the measurement took \GPUHours{} hours of graphics processing unit (GPU) time. Appendix~\ref{app:datasheet} lists the Hugging Face identifiers and revisions. Chat templates that insert the current date were rendered with a fixed date, so that prompts do not depend on the day of the run. Granite-3.3-2B and SmolLM3-3B add their default system prompts, and the SmolLM3 template of this revision leaves the system turn unclosed; we keep the templates as released. The $N=16$ games use Qwen3-1.7B and OLMo-2-1B.

\subsection{Numerical accuracy and validity}\label{sec:validity}
For every game, $256$ random coalitions were evaluated a second time in batches of a different size and composition, and hence with different padding. The root-mean-square difference of the two evaluations measures how much a value depends on its batch; its square, which estimates twice the variance of a single evaluation, has a median share of $\operatorname{Var}(v)$ of \NoiseShareMed{} and a largest share of \NoiseShareMax{}. Half precision can also shift values systematically, which a repeated half-precision evaluation does not reveal. We therefore evaluated the same $256$ coalitions of every game in single precision (bfloat16 for the $7$ and $8$ billion parameter models, which do not fit on the card in single precision): against the single-precision reference, the median root-mean-square deviation of the table is \RefDevMed{} of the standard deviation of $v$ and the sign of $v$ differs on \RefSignFlip{} of the coalitions. In the median per model this deviation is $0.6$ to $0.8$ times the repeat difference, close to the $1/\sqrt2$ expected if half precision adds only batch-dependent rounding, and the SV of its best additive fit over the $256$ coalitions are as small as those of the repeat difference, so half precision adds no systematic shift that we can detect. Against the bfloat16 reference the two numbers are \RefDevMedBF{} and \RefSignFlipBF{}. Because bfloat16 keeps three fewer mantissa bits than float16, this larger deviation mostly reflects the reference itself; it is systematic, and the SV of its best additive fit have a squared norm of $0.7$ to $1.5\times10^{-4}$ of $\lVert\phi\rVert_2^2$ in the median game of the three models. A further half-precision evaluation of the same coalitions recorded the probability mass of all answer tokens at the first answer position: its median is \MassMed{}, and it falls below $0.5$ on \MassLow{} of the coalitions, mostly for \MassLowWhere{}. The reference values and the masses are released per game. In $53$ games, $33$ of them TREC games of Granite-3.3-2B, the mass is below $0.5$ on more than half of the coalitions; without them, the most accurate configuration at every budget stays the same. Games recomputed after an interrupted run reproduced their values to the printed precision.

\subsection{Reference games}\label{sec:reference}
To compare with the games on which estimators are usually evaluated, we built four reference families. DistilBERT (log-odds): the same SST-2 inputs evaluated with the classifier of the shapiq language benchmark (lvwerra/distilbert-imdb), with the same word players and deletion rule and $v(S)$ the log-odds of its two classes, in single precision ($50$ games for $N=12$, $20$ for $N=16$). DistilBERT (shapiq~1.9): the sentiment game of shapiq~1.9.0 itself, whose players are the subword tokens of the classifier, whose absent tokens are replaced by the mask token and whose value is $2p(\text{positive}\mid S)-1$; its inputs are the first SST-2 sentences with exactly $N$ tokens ($50$ and $20$ games), and its batched evaluation agrees with the one-text-per-pass evaluation of shapiq to within $6\times10^{-6}$. DistilBERT (shapiq~1.4): the same coalitions with the value that shapiq used up to version~1.7, the probability of the predicted class signed by the class, $\operatorname{sign}(p-\tfrac12)\max(p,1-p)$ with $p=p(\text{positive}\mid S)$, which jumps by one where the prediction changes; the precomputed language games that shipped with shapiq up to version~1.4, which recent estimator papers use~\citep{thies2026}, contain this value. The DistilBERT inputs are sentiment sentences, as in the benchmark of shapiq, which uses movie reviews, so that all three DistilBERT families can be compared with the LLMs on the same task. SOUM: $50$ games per $N$ from shapiq with $50$ unanimity games each~\citep{muschalik2024}, whose sizes are drawn uniformly from $0$ to $N$.

\subsection{Exact indices}\label{sec:exact}
Every game is normalized to $v(\varnothing)=0$, as in shapiq. With the M\"obius (Harsanyi) dividends $m(T)=\sum_{S\subseteq T}(-1)^{|T|-|S|}v(S)$~\citep{harsanyi1963}, the SV and the SII of a pair are
\begin{equation}\label{eq:indices}
\phi_i=\sum_{T\ni i}\frac{m(T)}{|T|},\qquad \phi_{ij}^{\mathrm{SII}}=\sum_{T\supseteq\{i,j\}}\frac{m(T)}{|T|-1},
\end{equation}
and the FSII of order two is the coefficient vector of the game of degree two that is closest to $v$ in the least-squares norm weighted by the Shapley kernel, with $v(\varnothing)$ and $v([N])$ matched exactly~\citep{tsai2023}. All three are linear in the dividends~\citep{grabisch2000,tsai2023}; the FSII of a single player differs from its SV. For $N=12$ we compute the indices with the exact computer of shapiq and, independently, from the dividends; on the LLM games the two agree to a largest difference, relative to the largest entry, below $2\times10^{-14}$ for the SV and SII and below $10^{-8}$ for the FSII, where the least-squares solution of shapiq is the less accurate one; the values of shapiq serve as the reference. For $N=16$ the dividends are used.

\subsection{Estimators and scoring}\label{sec:estimators}
Table~\ref{tab:estimators} lists the estimators. A configuration is an estimator, the index it estimates and its settings. All estimators run with the defaults of shapiq~1.9.0. The defaults of LeverageSHAP, OddSHAP, RegressionMSR and ProxySHAP pair every sampled coalition with its complement~\citep{covertlee2021}; KernelSHAP, kADD-SHAP, PolySHAP, KernelSHAP-IQ, its inconsistent variant (Inc.\ KernelSHAP-IQ) and RegressionFSII, which do not by default, are run with and without pairing, while SVARM, SVARM-IQ, SHAP-IQ, UnbiasedKernelSHAP and ProxySPEX keep their unpaired default. This gives \NEstConfigs{} configurations of \NEstMethods{} estimators ($17$ for SV, $10$ for SII and $7$ for FSII). ShaplEIG~\citep{rundel2026shapleig}, which updates a Gaussian process after every query, is too slow for the \NRuns{} runs of the benchmark and was not evaluated. Every configuration is run at the budgets $B\in\{64,128,\dots,2{,}048\}$ for $N=12$, which is $1.6$--$50\%$ of the $4{,}096$ coalitions, and $B\in\{256,\dots,16{,}384\}$ for $N=16$, with three seeds each. A run is scored on the players for SV and on the pairs of players for SII and FSII by the RSE
\begin{equation}\label{eq:rse}
\relerr=\frac{\lVert\hat\phi-\phi\rVert_2^2}{\lVert\phi\rVert_2^2},
\end{equation}
by the precision of the top $k$ entries by absolute value ($k=N/4$ players, $k=10$ pairs) and by Spearman's rank correlation. The RSE is invariant to the scale of $v$, so games of different models and tasks can be pooled; its denominator differs between game families, which matters when error levels are compared across families. The zero estimate has $\relerr=1$. A run fails if the estimator raises an error, for example SPEX below its minimal budget, or returns the same value for every scored entry, for example the all-zero estimate of permutation sampling when the budget does not complete one permutation; precision and rank correlation are undefined in that case. A configuration that fails on any seed of a game counts as failed on that game. Of the \NRuns{} runs, \NRunsLLM{} are on LLM games and \NRunsRef{} on reference games; \NRunsError{} raised an error and \NRunsConstant{} returned a constant estimate.

\begin{table}[tp]
\centering\small
\caption{Estimators of shapiq~1.9.0 and the configurations evaluated for each index: ``default'' uses the defaults of shapiq, which pair every coalition with its complement for LeverageSHAP, OddSHAP, RegressionMSR and ProxySHAP, and ``paired'' switches pairing on for the other regression estimators. Interactions are estimated up to order two; OddSHAP selects the terms of its regression with a gradient-boosted tree surrogate. The budget is the number of value evaluations an estimator may request; sampling estimators can request the same coalition more than once: with $N=12$, $52$ to $89\%$ of the requests of permutation, stratified and Owen sampling of SV are distinct coalitions, and $19$ to $27\%$ of those of permutation sampling of the SII.}
\label{tab:estimators}
\setlength{\tabcolsep}{3.5pt}
\begin{tabular}{@{}lllll@{}}
\toprule
estimator & family & SV & SII & FSII\\
\midrule
PermutationSampling~\citep{castro2009,fumagalli2023} & sampling & default & default & \\
StratifiedSampling~\citep{maleki2013} & sampling & default & & \\
OwenSampling~\citep{okhrati2021} & sampling & default & & \\
SVARM~\citep{kolpaczki2024svarm} & sampling & default & & \\
SVARM-IQ~\citep{kolpaczki2024} & sampling & & default & default\\
SHAP-IQ~\citep{fumagalli2023} & sampling & & default & default\\
UnbiasedKernelSHAP~\citep{covertlee2021} & sampling & default & & \\
KernelSHAP~\citep{lundberg2017} & regression & default, paired & & \\
LeverageSHAP~\citep{musco2025} & regression & default & & \\
kADD-SHAP~\citep{pelegrina2023} & regression & default, paired & & \\
PolySHAP~\citep{fumagalli2026poly} & regression & default, paired & & \\
OddSHAP~\citep{fumagalli2026odd} & regression & default & & \\
KernelSHAP-IQ~\citep{fumagalli2024} & regression & & default, paired & \\
Inc.\ KernelSHAP-IQ~\citep{fumagalli2024} & regression & & default, paired & \\
RegressionFSII~\citep{tsai2023} & regression & & & default, paired\\
RegressionMSR~\citep{witter2025msr} & tree proxy & default & & \\
ProxySHAP~\citep{thies2026} & tree proxy & default & default & default\\
ProxySPEX~\citep{butler2025} & tree proxy & default & default & default\\
SPEX~\citep{kang2025} & sparse transform & default & default & default\\
\bottomrule
\end{tabular}
\end{table}

\subsection{Structural descriptors}\label{sec:descriptors}
Write $\hat v(T)=2^{-N}\sum_{S}(-1)^{|S\cap T|}v(S)$ for the Walsh--Hadamard (Fourier) coefficients of $v$. Under the uniform distribution on coalitions they decompose the variance, $\operatorname{Var}(v)=\sum_{T\ne\varnothing}\hat v(T)^2$, into the shares
\[
\sigma_k=\frac{\sum_{|T|=k}\hat v(T)^2}{\operatorname{Var}(v)}
\]
of the interaction orders $k$. The tail $1-\sum_{j\le d}\sigma_j=\sum_{j>d}\sigma_j$ is, by Parseval's identity, the squared error of the best approximation of $v$ by a function of degree $d$, relative to $\operatorname{Var}(v)$~\citep{odonnell2014}. The first-order coefficients are $\hat v(\{i\})=-\beta_i/2$, with $\beta_i$ the Banzhaf value. The regression estimators fit $v$ under the Shapley kernel instead, which puts most weight on small and large coalitions, so we also report $\rho_d$, the squared residual of the best fit of degree $d$ weighted by the Shapley kernel $\mu(S)\propto(N-1)/\bigl(\binom{N}{|S|}|S|(N-|S|)\bigr)$ over $0<|S|<N$, divided by the $\mu$-weighted variance of $v$; unlike KernelSHAP and the FSII, this fit is not pinned at $\varnothing$ and $[N]$. The spectral sparsity $s_{90}$ is the smallest number of nonzero-order coefficients that carry $90\%$ of the variance, and the middle-cut rank $r_{\mathrm{mid}}$ is the $\varepsilon$-rank of the mean-zeroed unfolding of $V$ that separates the first $N/2$ words from the rest, that is, the number of singular values needed to keep all but a fraction $\varepsilon=10^{-2}$ of its squared Frobenius norm. Up to one for the mean, it is the bond dimension a tensor-train surrogate of $v$ needs at that cut~\citep{oseledets2011,katar2026}.

\section{Ground-truth quality}\label{sec:quality}
\subsection{Floating-point noise}\label{sec:noise}
Two sources of error could make a table differ from the game it stands for: errors in the computation of the indices, which are negligible where two independent computations can be compared ($N=12$), and the floating-point noise of the forward passes. The noise share, the squared root-mean-square difference between two evaluations of the same coalitions divided by $\operatorname{Var}(v)$, has a median of \NoiseShareMed{} over the \NGamesLLM{} LLM games and exceeds $10^{-3}$ in $4$ games, with a largest value of \NoiseShareMax{}. Its median per model ranges from $1.2\times10^{-5}$ for OLMo-2-7B to $1.5\times10^{-4}$ for OLMo-2-1B with $N=16$; the single-precision DistilBERT (log-odds) games have a median noise share of $5\times10^{-14}$ and at most $3\times10^{-13}$. Estimates are scored against the exact indices of the released table, which is also the table the estimators query, so the noise does not enter the scores. It does limit how closely the indices of a table represent those of the noiseless model. The indices are linear in $v$; if the errors of single evaluations were independent across coalitions, with the variance implied by the measured share, the indices of a table would differ from the noiseless ones by a median RSE of $3.6\times10^{-6}$ for the SV, $1.9\times10^{-5}$ for the SII and $6\times10^{-6}$ for the FSII with $N=12$, and of $8\times10^{-6}$, $4.5\times10^{-5}$ and $9\times10^{-6}$ with $N=16$ ($95$th percentiles of $4\times10^{-5}$ to $2.0\times10^{-4}$). These floors are far below the errors of all interaction estimators and of the SV estimators with $N=12$ (at least $1.4\times10^{-4}$ in the median), but with $N=16$ the best SV errors reach $3.6\times10^{-5}$ at $16{,}384$ queries, so differences among SV estimators at that level describe the tables more than the models. The same caution applies with $N=12$ near $10^{-4}$, the level of RegressionMSR at $2{,}048$ queries, for the three models of $7$ and $8$ billion parameters, whose float16 and bfloat16 evaluations differ systematically by about that much. Every table is released with its own noise estimate, so that users can discard games or set error floors as needed.

\subsection{Prediction errors of the models}\label{sec:correctness}
The games explain the models as they are, including their errors. Table~\ref{tab:models} reports how often the full input favors the gold answer. On SST-2 the models are correct on $81$ to $100\%$ of the labeled inputs and on CoLA on $60$ to $76\%$; on TREC and SNLI the gold answer holds more than half of the answer mass for $8$ to $70\%$ and $62$ to $94\%$ of the inputs. Estimator accuracy is a property of the value function, not of the correctness of the prediction, so no game is excluded. Games with a wrong prediction are less additive than games with a correct one ($486$ against $1{,}188$ games; first-order share $0.39$ against $0.46$, median $s_{90}$ of $283$ against $141$), but the most accurate configuration is the same on both subsets in $17$ of the $18$ combinations of index and budget with $N=12$; the exception is the SII at $1{,}024$ queries, where SVARM-IQ instead of ProxySHAP is best on the games with a wrong prediction.

\begin{table}[tp]
\centering\small
\caption{Models and their games with $N=12$. Accuracy is the share of inputs on which the sign of $v([N])$ agrees with the gold label, on the $36$ labeled SST-2 inputs and on all $50$ inputs of the other tasks. The CoLA inputs are half acceptable, so the CoLA column is also the balanced accuracy; on SST-2 the balanced accuracy differs from the accuracy by at most $0.01$. For TREC and SNLI the target is the gold answer, so $v([N])>0$ means that the gold answer holds more than half of the probability mass on the answer tokens, and the share is a lower bound on accuracy. $|v([N])|$ is the median absolute log-odds of the full input over the $200$ games, noise the median noise share.}
\label{tab:models}
\begin{tabular}{lcccccc}
\toprule
model & SST-2 & CoLA & TREC & SNLI & $|v([N])|$ & noise\\
\midrule
Qwen3-1.7B & 0.92 & 0.72 & 0.22 & 0.84 & 14.6 & $1.1\times10^{-4}$\\
Qwen3-4B & 0.97 & 0.74 & 0.64 & 0.76 & 16.9 & $4.5\times10^{-5}$\\
Qwen3-8B & 0.94 & 0.74 & 0.70 & 0.94 & 15.4 & $3.4\times10^{-5}$\\
OLMo-2-1B & 1.00 & 0.60 & 0.08 & 0.62 & 1.9 & $1.4\times10^{-4}$\\
OLMo-2-7B & 0.92 & 0.76 & 0.60 & 0.78 & 5.8 & $1.2\times10^{-5}$\\
Mistral-7B & 0.89 & 0.74 & 0.40 & 0.76 & 14.0 & $1.7\times10^{-5}$\\
Granite-3.3-2B & 0.92 & 0.68 & 0.60 & 0.66 & 7.0 & $5.7\times10^{-5}$\\
SmolLM3-3B & 0.97 & 0.74 & 0.46 & 0.80 & 3.8 & $7.2\times10^{-5}$\\
Phi-4-mini & 0.81 & 0.72 & 0.62 & 0.84 & 3.1 & $9.3\times10^{-5}$\\
\midrule
DistilBERT (log-odds) & 0.92 & -- & -- & -- & 3.5 & $4.8\times10^{-14}$\\
\bottomrule
\end{tabular}
\end{table}

\section{The structure of LLM games}\label{sec:structure}
\subsection{LLM games and reference games}\label{sec:struct-ref}
\begin{figure}[tp]
\centering
\includegraphics[width=\linewidth]{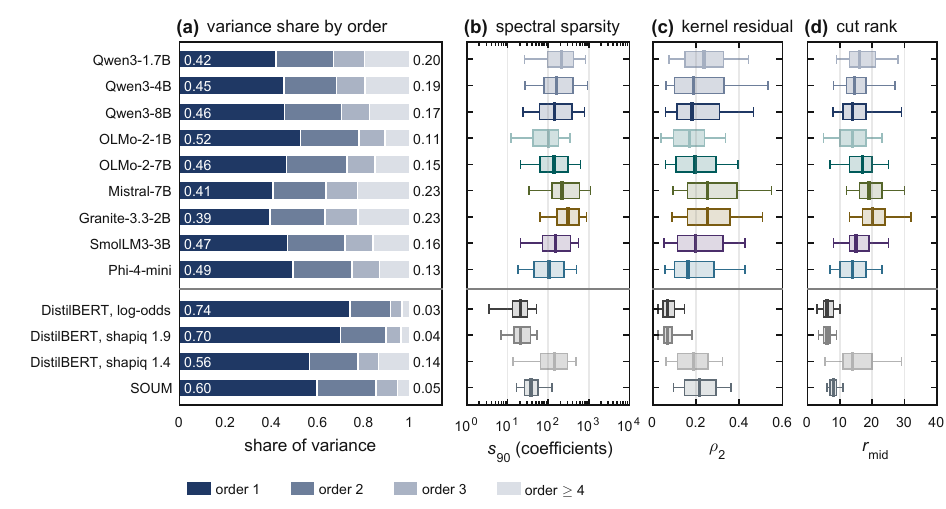}
\caption{Structure of the games with $N=12$. (a)~Mean share of $\operatorname{Var}(v)$ in Fourier coefficients of order $1$, $2$, $3$ and $\ge4$; the number in the bar is the first-order share and the number to its right the share of order $\ge4$. (b)~Spectral sparsity $s_{90}$, the number of coefficients that carry $90\%$ of the variance (log scale). (c)~Residual $\rho_2$ of the best fit of degree two under the Shapley kernel. (d)~Middle-cut $\varepsilon$-rank $r_{\mathrm{mid}}$ ($\varepsilon=10^{-2}$). Boxes span the quartiles, the thick tick marks the median and whiskers span the $5$th to $95$th percentiles. LLM rows contain $200$ games each, the reference rows $50$.}
\label{fig:structure}
\end{figure}

Figure~\ref{fig:structure} compares the LLM games with the reference games; order shares are means over games, the other descriptors medians. In the DistilBERT (log-odds) games $74\%$ of the variance lies in first-order Fourier coefficients and $3.3\%$ in orders four and above, $21$ coefficients carry $90\%$ of the variance, and the best fit of degree two under the Shapley kernel leaves a residual $\rho_2$ of $0.068$. The sentiment game of shapiq~1.9 is just as additive ($70\%$ and $3.8\%$, $s_{90}=21$, $\rho_2=0.067$). The LLM games are not. Their first-order share ranges from $0.39$ (Granite-3.3-2B) to $0.52$ (OLMo-2-1B), their share of order four and above from $0.11$ to $0.23$, the median $s_{90}$ from $101$ to $308$, $\rho_2$ from $0.16$ to $0.25$ and the median middle-cut rank from $14$ to $20$. Pooled over the nine models, $68\%$ of the games carry more than a tenth of their variance in orders four and above. Two reference families come closer. The shapiq~1.4 value, which jumps where the prediction of DistilBERT changes sign, lies inside the range of the LLMs on all four descriptors ($13.6\%$ in orders four and above, $s_{90}=145$, $\rho_2=0.19$, $r_{\mathrm{mid}}=14$). The SOUM games carry little variance in high orders ($5.4\%$, although all their coefficients of order four and above are nonzero) and have sparse spectra ($s_{90}=38$), but their $\rho_2$ of $0.22$ matches the LLM games; their unanimity games of large size are nonzero only on large coalitions, which the Shapley kernel weighs heavily.

\subsection{Tasks, sparsity and input size}\label{sec:struct-tasks}
The difference is not only a matter of tasks. On the same $50$ SST-2 sentences that make up the DistilBERT (log-odds) games, the LLM games have a first-order share of $0.61$, a share of order four and above of $0.10$, three times that of DistilBERT, a median $s_{90}$ of $69$ and a $\rho_2$ of $0.12$. Across tasks, acceptability judgments are the least additive (first-order share $0.25$, order four and above $0.32$, median $s_{90}$ of $492$, $\rho_2=0.34$) and sentiment the most additive. In absolute terms the Fourier spectra are sparse: the median LLM game needs $166$ of its $4{,}095$ coefficients, or $4\%$, for $90\%$ of the variance, eight times as many as a DistilBERT game. This sparsity belongs to the Fourier basis. The Harsanyi dividends of the same games, in which Ren et al.~\citep{ren2023sparse} find few salient interactions for trained networks, are dense: in the median game $3{,}216$ of the $4{,}095$ dividends exceed $5\%$ of the largest. With $N=16$ the order shares of Qwen3-1.7B and OLMo-2-1B change little, while the median $s_{90}$ rises from $215$ to $627$ and from $101$ to $204$ coefficients; as a fraction of the $65{,}535$ coefficients it falls, from $5.3$ to $1.0\%$ and from $2.5$ to $0.3\%$. The $N=16$ games use other inputs than the $N=12$ games, so these comparisons are between task samples, not between nested games.

\section{Estimator accuracy}\label{sec:results}
\begin{figure}[tp]
\centering
\includegraphics[width=\linewidth]{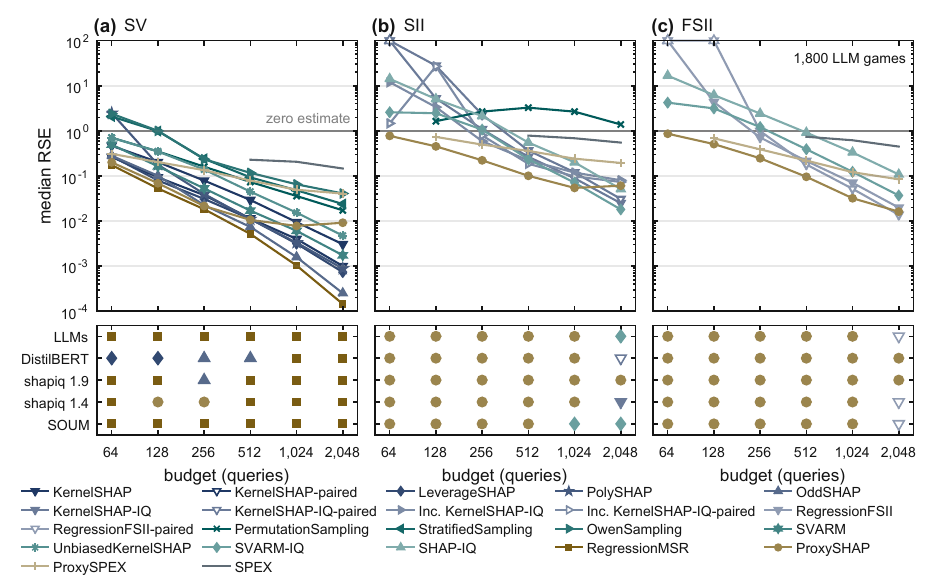}
\caption{Median RSE against the query budget on the $1{,}800$ LLM games with $N=12$, for the \NEstDistinct{} distinct configurations. Bootstrap $95\%$ intervals over inputs lie within $25\%$ of the median and are not drawn. The horizontal line is the error of the zero estimate; upward open triangles at the upper edge mark medians above $100$; for SPEX and ProxySPEX the median is over the games on which they ran. Points are missing where a configuration does not run (SPEX below $512$ queries) or returns a constant estimate on every game (ProxySPEX for the SII and the FSII and permutation sampling of the SII at $64$ queries). Colors group the estimators into regression, sampling, tree-proxy and sparse-transform methods, open markers denote the paired variants, and SPEX, which never wins, is drawn without markers. Below each panel, the most accurate configuration at every budget on the LLM games and on the four reference families (DistilBERT log-odds, its shapiq~1.9 and shapiq~1.4 values, and SOUM); on the LLM games every winner is more accurate than every other configuration at Holm-corrected $p<0.05$; the winners on the reference families are shown without a test.}
\label{fig:budget}
\end{figure}

Figure~\ref{fig:budget} shows the median error of every configuration on the $1{,}800$ LLM games with $N=12$, and Table~\ref{tab:winners} lists the most accurate configuration at every budget for $N=12$ and $N=16$.

\subsection{Equivalent configurations, tests and failures}\label{sec:protocol}
Five configurations form two groups that give identical estimates. Paired sampling makes KernelSHAP equivalent to the second-order regression of PolySHAP~\citep{fumagalli2026poly}, and in shapiq~1.9.0, which removes $v(\varnothing)$ and weights $\varnothing$ and $[N]$ heavily, kADD-SHAP with $k=2$ fits the same regression, although the two differ in general~\citep{fumagalli2026poly}. The paired KernelSHAP, PolySHAP and kADD-SHAP therefore agree to numerical precision, as do the unpaired PolySHAP and kADD-SHAP, at every budget except $N=12$ with $64$ queries, where the regression has more coefficients ($78$ or $79$) than queries. We list all \NEstConfigs{} configurations but rank, test and compare the \NEstDistinct{} distinct ones, under the names KernelSHAP-paired and PolySHAP. A configuration wins a cell if its median RSE over the pooled games is the lowest, and we test it against every other distinct configuration with a one-sided Wilcoxon signed-rank test over inputs, applied to the mean over the models of $\log_{10}\relerr$ and Holm-corrected within the cell, on the inputs on which both configurations ran. Every winner in Table~\ref{tab:winners} is better than every other testable configuration at $p<0.05$, with at least $50$ inputs per test; in $31$ of the $39$ cells the largest $p$ is below $10^{-5}$, and the largest overall is $1.5\times10^{-3}$, for the SII with $N=16$. All configurations ran on every game except those of three estimators. SPEX needs at least $512$ queries with $N=12$ and more than $256$ with $N=16$; above that it returns a constant estimate on up to $14\%$ of the games with $N=12$ and $21\%$ with $N=16$, and where it runs it queries $54$ to $69\%$ of its budget as distinct coalitions. With $N=12$ and $64$ queries, ProxySPEX for the SII and the FSII and permutation sampling of the SII return a constant estimate on every game; ProxySPEX also fails on $2.1\%$ and $0.1\%$ of the games at $128$ and $256$ queries.

\begin{table}[tp]
\centering\footnotesize
\caption{Most accurate configuration, its median RSE on the pooled LLM games and the number of models for which it is the most accurate (wins), by budget $B$. Every winner is better than every other testable configuration at Holm-corrected $p<0.05$ (one-sided Wilcoxon signed-rank test over inputs of the mean $\log_{10}$ RSE over models). The test treats the models as fixed; the wins column shows how far a winner holds across models.}
\label{tab:winners}
\setlength{\tabcolsep}{3pt}
\begin{tabular}{@{}rllcllcllc@{}}
\toprule
& \multicolumn{3}{c}{SV} & \multicolumn{3}{c}{SII} & \multicolumn{3}{c}{FSII}\\
\cmidrule(lr){2-4}\cmidrule(lr){5-7}\cmidrule(lr){8-10}
$B$ & configuration & RSE & wins & configuration & RSE & wins & configuration & RSE & wins\\
\midrule
\multicolumn{10}{@{}l}{$N=12$, $1{,}800$ games, $9$ models}\\
64 & RegressionMSR & $0.17$ & 9 & ProxySHAP & $0.78$ & 9 & ProxySHAP & $0.86$ & 9\\
128 & RegressionMSR & $0.053$ & 9 & ProxySHAP & $0.45$ & 9 & ProxySHAP & $0.51$ & 9\\
256 & RegressionMSR & $0.018$ & 9 & ProxySHAP & $0.22$ & 9 & ProxySHAP & $0.25$ & 9\\
512 & RegressionMSR & $5.2\times10^{-3}$ & 9 & ProxySHAP & $0.10$ & 9 & ProxySHAP & $0.096$ & 9\\
1{,}024 & RegressionMSR & $1.0\times10^{-3}$ & 9 & ProxySHAP & $0.054$ & 8 & ProxySHAP & $0.032$ & 9\\
2{,}048 & RegressionMSR & $1.4\times10^{-4}$ & 9 & SVARM-IQ & $0.018$ & 7 & RegressionFSII-paired & $0.014$ & 8\\
\midrule
\multicolumn{10}{@{}l}{$N=16$, $160$ games, $2$ models}\\
256 & RegressionMSR & $0.044$ & 2 & ProxySHAP & $0.47$ & 2 & ProxySHAP & $0.50$ & 2\\
512 & RegressionMSR & $0.017$ & 2 & ProxySHAP & $0.27$ & 2 & ProxySHAP & $0.26$ & 2\\
1{,}024 & RegressionMSR & $5.0\times10^{-3}$ & 2 & ProxySHAP & $0.13$ & 2 & ProxySHAP & $0.11$ & 2\\
2{,}048 & RegressionMSR & $1.3\times10^{-3}$ & 2 & ProxySHAP & $0.075$ & 2 & ProxySHAP & $0.046$ & 2\\
4{,}096 & RegressionMSR & $4.3\times10^{-4}$ & 2 & SVARM-IQ & $0.050$ & 1 & ProxySHAP & $0.022$ & 2\\
8{,}192 & RegressionMSR & $1.1\times10^{-4}$ & 2 & SVARM-IQ & $0.017$ & 1 & RegressionFSII-paired & $0.011$ & 2\\
16{,}384 & RegressionMSR & $3.6\times10^{-5}$ & 2 & SVARM-IQ & $5.6\times10^{-3}$ & 1 & RegressionFSII-paired & $4.1\times10^{-3}$ & 2\\
\bottomrule
\end{tabular}
\end{table}

\subsection{Shapley values}\label{sec:res-sv}
RegressionMSR is the most accurate configuration at every budget, for every model and for both $N$. With $N=12$ its median RSE falls from $0.17$ at $64$ queries to $5.2\times10^{-3}$ at $512$ and $1.4\times10^{-4}$ at $2{,}048$, and at $512$ queries it ranges from $3.6\times10^{-3}$ (Phi-4-mini) to $7.1\times10^{-3}$ (Granite-3.3-2B and Mistral-7B) across models and is the best configuration on $60\%$ of the games. For every model with $N=12$, from $512$ queries on, its median precision among the top quarter of the players is $1.00$ and its median Spearman correlation with the exact values is at least $0.97$. The runner-up is ProxySHAP up to $256$ queries and OddSHAP from $512$ on, with $1.2$ to $1.7$ times the error of RegressionMSR. The regression estimators without a proxy, LeverageSHAP, KernelSHAP-paired and PolySHAP, reach about twice the error of RegressionMSR at $512$ queries ($0.011$); paired sampling reduces the error of KernelSHAP by a factor of $1.8$ at $64$ queries and of $3$ at $2{,}048$. ProxySHAP stops improving beyond $512$ queries ($0.011$, $7.8\times10^{-3}$ and $9.2\times10^{-3}$ at $512$, $1{,}024$ and $2{,}048$). Both proxy estimators fit the same kind of gradient-boosted proxy, but in its default setting ProxySHAP returns the indices of the proxy, whereas RegressionMSR adds a Monte Carlo estimate of the indices of the residual, which keeps its error decreasing with the budget. Among the sampling estimators SVARM is the most accurate ($0.017$ at $512$ queries); at $2{,}048$ queries permutation sampling only matches RegressionMSR at $256$ ($0.017$ against $0.018$), and stratified and Owen sampling stay above it ($0.024$ and $0.041$).

\subsection{Pairwise interactions}\label{sec:res-int}
For the SII and the FSII the proxy estimator ProxySHAP is the most accurate configuration up to $1{,}024$ queries. With $64$ queries it is the only configuration whose median RSE is below that of the zero estimate ($0.78$ for the SII and $0.86$ for the FSII), and its median precision among the ten largest pairs grows from $0.37$ at $64$ queries to $0.67$ at $256$ and $0.80$ at $512$, where its median RSE is $0.10$ for both indices. It wins for all nine models up to $512$ queries. Like the SV variant, it stops improving at the largest budgets: its SII error is $0.054$ at $1{,}024$ queries and $0.061$ at $2{,}048$. At $2{,}048$ queries the consistent estimators take over, SVARM-IQ for the SII ($0.018$, best for seven models, precision $0.90$) and the paired RegressionFSII for the FSII ($0.014$, best for eight models). The other regression estimators of interactions are unstable at small budgets: the paired variants of KernelSHAP-IQ, Inc.\ KernelSHAP-IQ and RegressionFSII have median RSEs between $27$ and $8{,}000$ at $128$ queries. Permutation sampling of the SII becomes less accurate as the budget grows from $128$ to $512$ queries (median RSE $1.6$, $2.7$ and $3.3$) before it improves. On $20$ games of Qwen3-4B, $83\%$ of the pair estimates are still zero at $128$ queries: a permutation costs $68$ evaluations with $N=12$, so only one permutation is completed, and it updates only the $11$ pairs adjacent in it. The error is then at least the share of the missing pairs in $\lVert\phi^{\mathrm{SII}}_2\rVert^2$, the squared norm of the pairwise SII. At $512$ queries only $32\%$ of the estimates are zero, but the others rest on a few samples whose variance exceeds the interactions themselves.

\subsection{Larger inputs}\label{sec:res-n16}
With $N=16$ the same configurations win, and the change from ProxySHAP to the consistent interaction estimators comes at two to four times the budget: SVARM-IQ is best for the SII from $4{,}096$ queries and the paired RegressionFSII for the FSII from $8{,}192$ (Table~\ref{tab:winners}). For the SII the two models disagree from $4{,}096$ queries on, with KernelSHAP-IQ best for one and SVARM-IQ for the other. For Qwen3-1.7B and OLMo-2-1B, the two models with games of both sizes, the median error of RegressionMSR, per model and at a fixed budget between $256$ and $2{,}048$ queries, is $2.5$ to $12$ times higher with $N=16$ than with $N=12$, that of SVARM-IQ $3.8$ to $7.8$ times and that of ProxySHAP for the SII only $1.3$ to $3.1$ times. At a fixed fraction of the coalitions, that is with $16$ times the queries, the error of RegressionMSR is $20$ to $50$ times lower with $N=16$. Median run times are below one second except for ProxySPEX, which tunes its proxy by a cross-validated grid search, and, with $N=16$, for SVARM-IQ from $1{,}024$ queries and for SPEX, OddSHAP and SVARM at the largest budgets (Appendix~\ref{app:compute}).

\section{Transfer from proxy benchmarks}\label{sec:transfer}
A proxy benchmark can mislead in two ways: about how accurate an estimator is on LLM games, and about which estimator to choose. We examine both and then ask which properties of a game make it hard.
\subsection{Error levels}\label{sec:errlevels}
The proxies misjudge how accurate the estimators are, and they do so differently for different estimator families. At $512$ queries with $N=12$, the median RSE of the regression and proxy estimators of SV and of permutation, stratified and Owen sampling is $3.3$ to $6.1$ times higher on the LLM games than on DistilBERT (log-odds), but that of SVARM only $1.3$ times. For the SII and FSII the regression and proxy estimators are $1.2$ to $4.4$ times less accurate on the LLM games, whereas SVARM-IQ and SHAP-IQ have about half the RSE. That reversal is an effect of the denominator of Eq.~\eqref{eq:rse}: the pairwise interactions of LLM games are larger relative to their variance, so a given absolute error is a smaller relative one. Measured instead by the squared error divided by $\operatorname{Var}(v)$, SVARM-IQ and SHAP-IQ are $1.1$ and $1.3$ times less accurate on the LLM games, and the SV regression estimators, RegressionMSR and ProxySHAP $2.8$ to $4.4$ times. Part of the gap comes from the tasks. Restricted to the same $50$ SST-2 sentences, the RSE ratios at $512$ queries fall to $1.8$ to $2.8$ for the SV regression estimators, RegressionMSR and ProxySHAP, to $1.1$ for SVARM and to $0.8$ for SVARM-IQ, so the LLM games remain harder on identical inputs. The sentiment game of shapiq~1.9 is closer to the LLM games: on the same task its ratios for the SV regression estimators are $1.2$ to $1.9$, against $2.0$ to $2.8$ for DistilBERT (log-odds). The shapiq~1.4 value, whose jumps make it harder, puts most configurations within a factor of $1.5$ of the LLM games, and on SST-2 it is harder than the LLM games for every SV estimator (ratios of $0.48$ to $0.92$). Against SOUM the ratios go in both directions, from $0.40$ for the paired KernelSHAP-IQ and $0.41$ for ProxySPEX to $3.0$ for UnbiasedKernelSHAP.

\begin{figure}[tp]
\centering
\includegraphics[width=\linewidth]{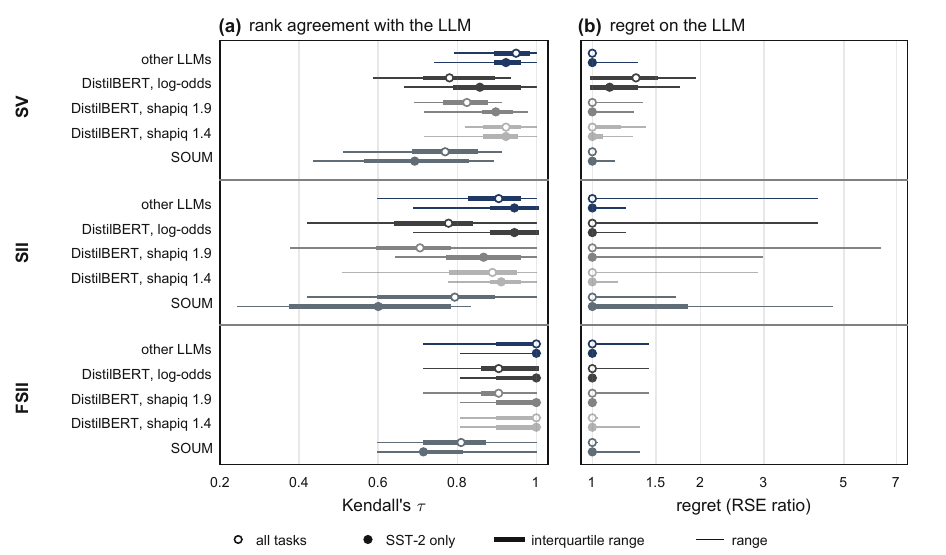}
\caption{Transfer of estimator rankings to LLM games ($N=12$), by index and source, over all tasks (open markers) and with sources and targets restricted to SST-2 (filled markers; SOUM enters both unchanged). (a) Kendall's $\tau$ between the orderings of the configurations by median RSE on the source and on an LLM. (b) Regret, the RSE on the LLM of the configuration that is best on the source divided by that of the best configuration on the LLM (log scale). Markers are medians, thick bars interquartile ranges and thin bars ranges over the six budgets and the source--target pairs: $9$ LLM targets per reference family and $72$ ordered pairs of distinct LLMs at each budget. Only $5$ to $7$ FSII configurations are compared, so $\tau$ moves in steps of $0.1$ to $0.2$.}
\label{fig:transfer}
\end{figure}

\subsection{Rankings}\label{sec:rankings}
Figure~\ref{fig:transfer} asks whether the ordering of the configurations, which is what a practitioner needs, carries over. For every index and budget we order the configurations by their median RSE over the games on which they ran, on a source (a reference family or another LLM) and on a target LLM, and compute Kendall's $\tau$ between the two orderings and the regret, the RSE on the target of the configuration that is best on the source divided by that of the best configuration on the target. To separate the task from the model, the comparison is made twice: over all tasks, and with sources and targets restricted to SST-2. With $N=12$, another LLM is the best predictor in the median: over all tasks the median $\tau$ is $0.95$ for SV and $0.90$ for the SII, and the regret is $1$ in every SV comparison. DistilBERT (log-odds) agrees less over all tasks (median $\tau$ of $0.78$ for both indices) and selects LeverageSHAP or OddSHAP instead of RegressionMSR up to $512$ queries, with a median regret of $1.32$ and a largest of $1.93$ for SV. These selections are not significant on the source: on the DistilBERT (log-odds) games RegressionMSR does not differ significantly from the selected estimator at $64$, $128$ and $512$ queries (two-sided Wilcoxon test over the $50$ games, $p\ge0.17$) and is significantly worse only at $256$, so DistilBERT does not reveal the advantage that RegressionMSR has on every LLM. On SST-2 alone most of the gap in $\tau$ closes: DistilBERT (log-odds) reaches a median $\tau$ of $0.86$ for SV and $0.94$ for the SII, against $0.92$ and $0.94$ for another LLM, and its regret falls to a median of $1.12$ (largest $1.74$) for SV and to at most $1.24$ for the SII, so the remaining disagreement on interactions is mostly one of tasks.

The shapiq~1.4 game, whose structure lies inside the range of the LLM games, transfers about as well as another LLM: over all tasks its median $\tau$ is $0.92$, $0.89$ and $1.00$ for SV, SII and FSII, against $0.95$, $0.90$ and $1.00$, and its largest regret is $1.4$, $2.9$ and $1.03$, against $1.00$, $4.2$ and $1.4$. The interaction estimators are hardest to choose at the budget where ProxySHAP stops being best: at $2{,}048$ queries the largest SII regret over all tasks is $4.2$ for DistilBERT (log-odds) and, between two LLMs, also $4.2$. For the shapiq~1.9 game it is $6.3$. A regret counts the configuration with the lowest median on the source even where the source does not separate it significantly from the next: on the shapiq~1.9 game, ProxySHAP and KernelSHAP-IQ-paired do not differ significantly ($p=0.15$), and the latter would give $4.2$. SOUM orders the SV estimators least well (median $\tau$ of $0.77$), and on SST-2, where the LLM games are most additive, its median $\tau$ for the SII falls to $0.60$, with a largest regret of $4.6$. With $N=16$, on $20$ inputs per task and with a single other LLM as source, DistilBERT (log-odds) on SST-2 orders the SV estimators slightly better than the other LLM (median $\tau$ of $0.92$ against $0.89$) and the SII estimators slightly worse ($0.82$ against $0.87$); over all tasks the shapiq~1.4 game orders the SII estimators better than the other LLM ($0.94$ against $0.87$).

\begin{figure}[tp]
\centering
\includegraphics[width=\linewidth]{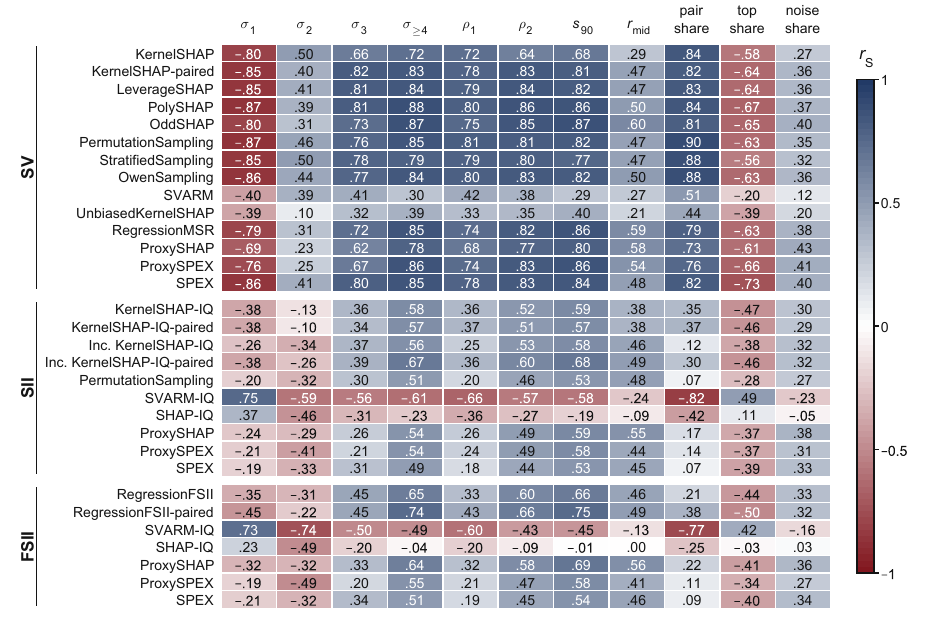}
\caption{Spearman correlation $r_S$, over the $1{,}800$ LLM games with $N=12$, between the error ($\log_{10}$ RSE, mean over seeds) of every distinct configuration at $512$ queries and descriptors of the game: the variance shares $\sigma_1,\dots,\sigma_{\ge4}$ of the Fourier orders, the Shapley-kernel residuals $\rho_1$ and $\rho_2$, the spectral sparsity $s_{90}$, the middle-cut rank $r_{\mathrm{mid}}$, the pair share $\lVert\phi^{\mathrm{SII}}_2\rVert^2/(\lVert\phi\rVert^2+\lVert\phi^{\mathrm{SII}}_2\rVert^2)$ with $\phi^{\mathrm{SII}}_2$ the vector of pairwise SII, the share of $\sum_i|\phi_i|$ held by the $N/4$ largest players (top share), and the noise share. Navy: higher error on games with a larger value of the descriptor; bordeaux: lower error. Because the noise share is divided by $\operatorname{Var}(v)$, it is larger on games of small variance, which are also less additive ($r_S=-0.32$ with $\sigma_1$); its association with the error does not mean that the noise enters the scores.}
\label{fig:difficulty}
\end{figure}

\subsection{Game structure and estimator error}\label{sec:difficulty}
Figure~\ref{fig:difficulty} relates the error of every configuration at $512$ queries to the structure of the game, over the LLM games with $N=12$. For the regression, proxy, sparse-transform and permutation-type estimators of SV the error falls with the first-order share (Spearman correlation $r_S$ from $-0.69$ to $-0.87$) and rises with the residual $\rho_2$ ($r_S$ from $0.64$ to $0.86$), with the spectral sparsity $s_{90}$ and with the weight of pairwise interactions ($r_S$ up to $0.90$); for SVARM and UnbiasedKernelSHAP the same associations are weaker ($r_S=-0.40$ and $-0.39$ with the first-order share). These associations hold within models: for PolySHAP, $r_S$ with the first-order share lies between $-0.89$ and $-0.83$ in each of the nine models. For the interaction estimators the relation splits by family. The regression, proxy and sparse-transform estimators become less accurate as the residual of a degree-two fit grows ($r_S$ of $0.44$ to $0.66$ with $\rho_2$). SVARM-IQ behaves in the opposite way: its RSE is largest on nearly additive games ($r_S=0.75$ with the first-order share) and smallest when pairwise interactions carry much of the attribution ($r_S=-0.82$ with the pair share, between $-0.88$ and $-0.79$ within models), and SHAP-IQ shows the same pattern more weakly. This is a denominator effect, seen here within the LLM games (divided by $\operatorname{Var}(v)$ instead, the error of SVARM-IQ rises with the pair share, $r_S=0.54$): the Monte Carlo estimators of interactions spread their sampling error over the whole game, while the RSE divides by the norm of the pairwise interactions alone. The proxies lie at the additive end of this range (Figure~\ref{fig:structure}).

\FloatBarrier
\section{Discussion}\label{sec:discussion}
\subsection{Recommendations for practitioners}\label{sec:recommendations}
Among the estimators of shapiq~1.9.0, the results give a single choice for SV of LLM inputs with $12$ to $16$ words: RegressionMSR with default settings, which was also the best shapiq baseline on the nine Qwen games of~\citep{uribarri2026}. It was the most accurate configuration at every budget, for every model and for both input sizes, and with $N=12$ it recovers the top quarter of the players in the median game from $512$ queries on, at about $0.1$ seconds per run. OddSHAP comes closest, with $1.4$ to $1.7$ times its error from $512$ queries on; the regression estimators without a tree model, LeverageSHAP and KernelSHAP-paired, have about twice its error at $512$ queries and five to seven times at $2{,}048$. Pairwise interactions need larger budgets, and the choice depends on the budget. With $N=12$, ProxySHAP is the most accurate estimator of the SII and the FSII up to $1{,}024$ queries, although at $256$ queries it still recovers only two thirds of the ten largest pairs, so interaction explanations at this budget should be read as exploratory; from $2{,}048$ queries SVARM-IQ for the SII and the paired RegressionFSII for the FSII are more accurate. With $N=16$ the same estimators win, and the switch comes at $4{,}096$ queries for the SII and $8{,}192$ for the FSII. Because ProxySHAP stops improving at large budgets and the winners for the SII differ between models there, a check on a few exact games of the model at hand is advisable when the choice matters; \Bench{} provides such games for nine models.

\subsection{Implications for estimator benchmarks}\label{sec:disc-bench}
DistilBERT games with a log-odds or a $2p-1$ value are more additive and sparser than LLM games, and SOUM games are sparser, although under the Shapley kernel they are as far from degree two as the LLM games. On log-odds DistilBERT the SV regression estimators and ProxySHAP look four to six times more accurate than on LLM games over all tasks, and about two to three times on the same sentences. The orderings of the estimators transfer better than the error levels, in particular on the same task, but at small budgets log-odds DistilBERT does not favor the best SV estimator for LLMs over estimators with up to twice its error, and at $256$ queries even prefers OddSHAP. At the budget where the best interaction estimator changes, a choice made on log-odds DistilBERT or on another LLM can have four times the error of the best on some LLM. The jump-valued game of the precomputed shapiq~1.4 games, which recent estimator papers use, resembles the LLM games in structure and in the rankings it gives, and on the same task it is harder than the LLM games for every SV estimator: the value function decides what a benchmark measures as much as the model does. With $N=12$, another LLM predicts the ordering on an LLM at least as well as any proxy in the median, and over all tasks the shapiq~1.4 game comes closest; with $N=16$, where only two models can be compared, the shapiq~1.4 game orders the SII estimators better than the other LLM over all tasks (median $\tau$ of $0.94$ against $0.87$). We therefore suggest that estimator benchmarks include LLM games; \Bench{} provides them as shapiq games with exact values, so that adding them requires a few lines of code and no GPU.

\subsection{Implications of the game structure}\label{sec:disc-structure}
The structural results extend the measurement of~\citep{katar2026} from six models on sentiment sentences to nine models, four tasks and two input sizes. LLM games carry more than a tenth of their variance in interactions of order four and above in two thirds of the cases, and this share, the residual of a degree-two fit and the spectral sparsity $s_{90}$ are among the descriptors most strongly associated with the error of the regression, proxy and sparse-transform estimators. This supports approaches that adapt to the interaction structure, for example regressions of higher degree~\citep{fumagalli2026poly,pelegrina2023} whose terms are selected from the data~\citep{fumagalli2026odd}, or surrogates whose size is tuned on the queried values~\citep{butler2025} and, for tensor trains, set by the cross-cut interactions~\citep{katar2026}.

\subsection{Limitations}\label{sec:limitations}
The games have at most $16$ players, which is what exhaustive evaluation of LLMs allows today; longer prompts can only be studied with estimated references. Players are words removed by deletion, which produces inputs the models were not trained on~\citep{hase2021ood}, and the value is the log-odds at the first answer token, which need not match the answer a model would generate~\citep{wang2024firsttoken}. Other removal schemes, such as masking or marginalizing over replacements, and other values, such as the probability of a generated sequence, define different games, and so do other prompt formats, to which LLM predictions are sensitive~\citep{sclar2024}. The tasks are four English classification tasks with one zero-shot prompt each, on public benchmark sentences that the models may have seen in training, and the models are open models of at most $8$ billion parameters in half precision. All estimators were run with their shapiq defaults; tuned hyperparameters can change the ranking, and in particular ProxySHAP with its optional residual correction, which we did not run, may keep improving where the default stops. ShaplEIG was not evaluated because of its run time, and ArraySHAP~\citep{uribarri2026}, which is not part of shapiq, was not evaluated either. The DistilBERT games cover SST-2 only, so comparisons with DistilBERT combine the effect of the model with that of the task; we therefore also compare them on identical inputs. The $N=16$ games come from two models only. Finally, the structural descriptors correlate with each other, so Figure~\ref{fig:difficulty} shows associations rather than separate causes.

\section*{Code and data availability}
The value tables, exact indices, estimator results, the measurement and benchmark scripts, a Python loader and the scoring script are available at \RepoURL{} under the MIT license (code) and CC BY 4.0 (value tables, indices and results). The input sentences, which the value files quote, are distributed under the terms of their sources (SNLI: CC BY-SA 4.0; SST-2, CoLA and TREC: no license stated by the source, used as released for research); every game also records the source split and index of its input. Appendix~\ref{app:datasheet} lists the licenses of all models and data.

\FloatBarrier
\bibliographystyle{unsrtnat}
{\emergencystretch=2em\microtypesetup{protrusion=true,expansion=true}\bibliography{refs}}

\appendix
\section{Datasheet}\label{app:datasheet}
The questions follow~\citet{gebru2021}, shortened to those that apply to a dataset of computed values.

\subsection{Motivation}\label{app:ds-motivation}
\Bench{} was created to evaluate estimators of SV and Shapley interactions on games induced by LLMs, for which exact values were not available at scale. It was created by the author without external funding.

\subsection{Composition}\label{app:ds-composition}
An instance is a game: the values $v(S)$ of all $2^N$ coalitions of the words of one input under one model, stored as a float64 vector in binary coalition order, with player $1$ as the most significant bit. There are \NGamesLLM{} LLM games ($9\times200$ with $N=12$, $2\times80$ with $N=16$) and $310$ reference games. Each game comes with its source example (dataset, split and index), its task and target, the noise subset of $256$ coalitions with the difference of the repeated evaluation, the single- or bfloat16-precision values and the answer-token probability mass on the same coalitions, and its exact SV, SII and FSII. The estimator results hold one row per game, configuration, budget and seed. The inputs are short public English sentences and questions; they contain no personal data beyond what the source datasets contain, and some SST-2 and SNLI sentences may be offensive in tone.

\subsection{Collection and preprocessing}\label{app:ds-collection}
Inputs were selected by the deterministic rules of Table~\ref{tab:tasks} (bench/select\_instances.py). Values were computed by bench/measure.py and bench/reference\_games.py between 4 and 5 December 2026, the noise and precision checks by bench/validity.py, and the estimator runs by bench/run\_estimators.py with shapiq~1.9.0. No value was edited or removed.

\subsection{Uses}\label{app:ds-uses}
Intended uses are the evaluation of estimators of SV and interaction indices, the study of the structure of LLM value functions, and the development of surrogates and tests. The games describe the models, prompts and deletion rule used here; they do not measure the importance of words to humans, and should not be read as explanations of the tasks.

\subsection{Distribution and maintenance}\label{app:ds-distribution}
The data are released at \RepoURL{} with a versioned archive (v1.0) under the licenses of the availability statement; the input texts keep the licenses of their sources (Table~\ref{tab:licenses}). Errors are corrected in numbered releases with a change log; issues can be reported in the repository, which the author maintains.

\begin{table}[tb]
\centering\small
\caption{Models and data: Hugging Face identifiers, revisions used and licenses. $^{a}$Weights read from model.safetensors of 5ee4bcd, the automatic conversion of 0fc02cd, whose $104$ tensors equal those of pytorch\_model.bin.}
\label{tab:licenses}
\setlength{\tabcolsep}{4pt}
\begin{tabular}{@{}llll@{}}
\toprule
name & Hugging Face identifier & revision & license\\
\midrule
Qwen3-1.7B & Qwen/Qwen3-1.7B & 70d244c & Apache 2.0\\
Qwen3-4B & Qwen/Qwen3-4B & 1cfa9a7 & Apache 2.0\\
Qwen3-8B & Qwen/Qwen3-8B & b968826 & Apache 2.0\\
OLMo-2-1B & allenai/OLMo-2-0425-1B-Instruct & 48d788e & Apache 2.0\\
OLMo-2-7B & allenai/OLMo-2-1124-7B-Instruct & 470b1fb & Apache 2.0\\
Mistral-7B & mistralai/Mistral-7B-Instruct-v0.3 & c170c70 & Apache 2.0\\
Granite-3.3-2B & ibm-granite/granite-3.3-2b-instruct & 707f574 & Apache 2.0\\
SmolLM3-3B & HuggingFaceTB/SmolLM3-3B & a07cc9a & Apache 2.0\\
Phi-4-mini & microsoft/Phi-4-mini-instruct & cfbefac & MIT\\
DistilBERT & lvwerra/distilbert-imdb & 0fc02cd$^{a}$ & Apache 2.0\\
\midrule
SST-2 & stanfordnlp/sst2 & 8d51e7e & none stated by the source\\
CoLA & nyu-mll/glue (cola) & bcdcba7 & none stated by the source\\
TREC & SetFit/TREC-QC & 0a34640 & none stated by the source\\
SNLI & stanfordnlp/snli & cdb5c3d & CC BY-SA 4.0\\
\bottomrule
\end{tabular}
\end{table}

\FloatBarrier
\section{Prompts}\label{app:prompts}
The user turn of every prompt is given below, with \{a\} the input (premise for SNLI) and \{b\} the hypothesis; it is wrapped in the chat template of the model with the generation prompt appended.
\begingroup
\begin{description}[leftmargin=1.5em,itemsep=2pt,font=\normalfont]
\item[SST-2:] ``Is the sentiment of the following movie review positive or negative? Answer with a single word.\textbackslash n\textbackslash nReview: \{a\}''
\item[CoLA:] ``Is the following sentence grammatically acceptable in English? Answer with yes or no.\textbackslash n\textbackslash nSentence: \{a\}''
\item[TREC:] ``What kind of answer does the following question ask for? Answer with one word: abbreviation, entity, description, person, location, or number.\textbackslash n\textbackslash nQuestion: \{a\}''
\item[SNLI:] ``Premise: \{a\}\textbackslash nHypothesis: \{b\}\textbackslash n\textbackslash nDoes the premise entail the hypothesis? Answer with one word: yes, maybe, or no.''
\end{description}
\endgroup

\section{Compute and protocol}\label{app:compute}
\subsection{Compute}\label{app:compute-time}
The LLM tables took \GPUHours{} GPU hours on one RTX~4090, including runs that were interrupted and resumed, and the validity checks \ValidityHours{} hours. Besides the \NPassesM{} million forward passes of the value tables, the repeated evaluation of the noise subsets took $256$ forward passes per LLM game ($501{,}760$ in total), and the validity checks twice as many, one half-precision evaluation for the answer-token mass and one in single precision or bfloat16 ($1{,}003{,}520$ in total). The \NRuns{} estimator runs took \CPUHours{} processor-core hours on a $32$-thread desktop processor (median times per run in Table~\ref{tab:runtime}).

\begin{table}[!htb]
\centering\footnotesize
\caption{Median time in seconds of one run on the LLM games, on one core with $16$ runs in parallel, at the budgets $B$ in the column heads; copies of an equivalent configuration are omitted.}
\label{tab:runtime}
\setlength{\tabcolsep}{3pt}
\begin{tabular}[t]{@{}lrrrr@{}}
\toprule
& \multicolumn{2}{c}{$N=12$} & \multicolumn{2}{c}{$N=16$}\\
\cmidrule(lr){2-3}\cmidrule(lr){4-5}
configuration & 512 & 2{,}048 & 2{,}048 & 16{,}384\\
\midrule
\multicolumn{5}{@{}l}{SV}\\
KernelSHAP & 0.018 & 0.092 & 0.083 & 0.62\\
KernelSHAP-paired & 0.011 & 0.057 & 0.052 & 0.40\\
LeverageSHAP & 0.0045 & 0.014 & 0.013 & 0.12\\
OddSHAP & 0.067 & 0.17 & 0.19 & 8.9\\
OwenSampling & 0.019 & 0.085 & 0.080 & 0.65\\
PermutationSampling & 0.0039 & 0.015 & 0.010 & 0.11\\
PolySHAP & 0.022 & 0.10 & 0.12 & 0.85\\
ProxySHAP & 0.070 & 0.13 & 0.14 & 0.81\\
ProxySPEX & 4.9 & 12 & 13 & 62\\
RegressionMSR & 0.075 & 0.13 & 0.14 & 0.90\\
SPEX & 0.77 & 0.98 & 0.94 & 4.2\\
SVARM & 0.054 & 0.16 & 0.21 & 1.3\\
StratifiedSampling & 0.015 & 0.062 & 0.053 & 0.50\\
UnbiasedKernelSHAP & 0.018 & 0.094 & 0.091 & 0.64\\
\bottomrule
\end{tabular}
\hfill
\begin{tabular}[t]{@{}lrrrr@{}}
\toprule
& \multicolumn{2}{c}{$N=12$} & \multicolumn{2}{c}{$N=16$}\\
\cmidrule(lr){2-3}\cmidrule(lr){4-5}
configuration & 512 & 2{,}048 & 2{,}048 & 16{,}384\\
\midrule
\multicolumn{5}{@{}l}{SII}\\
Inc.\ KernelSHAP-IQ & 0.021 & 0.10 & 0.12 & 0.84\\
Inc.\ KernelSHAP-IQ-paired & 0.015 & 0.067 & 0.081 & 0.59\\
KernelSHAP-IQ & 0.019 & 0.099 & 0.10 & 0.74\\
KernelSHAP-IQ-paired & 0.013 & 0.065 & 0.072 & 0.52\\
PermutationSampling & 0.0044 & 0.018 & 0.017 & 0.16\\
ProxySHAP & 0.073 & 0.13 & 0.13 & 0.81\\
ProxySPEX & 4.9 & 12 & 13 & 62\\
SHAP-IQ & 0.022 & 0.10 & 0.11 & 0.81\\
SPEX & 0.77 & 0.99 & 0.95 & 4.2\\
SVARM-IQ & 0.40 & 0.83 & 1.8 & 11\\
\midrule
\multicolumn{5}{@{}l}{FSII}\\
ProxySHAP & 0.071 & 0.13 & 0.13 & 0.80\\
ProxySPEX & 4.9 & 12 & 13 & 60\\
RegressionFSII & 0.018 & 0.093 & 0.097 & 0.67\\
RegressionFSII-paired & 0.012 & 0.061 & 0.063 & 0.46\\
SHAP-IQ & 0.020 & 0.099 & 0.10 & 0.80\\
SPEX & 0.77 & 0.99 & 0.94 & 4.1\\
SVARM-IQ & 0.36 & 0.76 & 1.7 & 9.9\\
\bottomrule
\end{tabular}
\end{table}

\subsection{Loading and scoring}\label{app:loading}
In the released package, exactllm.load(model, task, n, i) returns a game as a shapiq game with its exact indices, and exactllm.score(make\_estimator, index, budgets, seeds) scores an estimator by the benchmark protocol, reports the median RSE and failure rate per model and budget for comparison with the leaderboard, and with the same seeds reproduces the released runs exactly.

\end{document}